\documentclass[letterpaper, 10 pt, conference]{ieeeconf}
\usepackage{url}

\IEEEoverridecommandlockouts
\usepackage{amsmath}
\usepackage{amssymb}
\usepackage{graphicx}
\usepackage{float}
\usepackage{cite}
\usepackage{stfloats}
\usepackage{booktabs}
\usepackage{array}
\newcolumntype{L}[1]{>{\raggedright\arraybackslash}p{#1}}
\usepackage{xcolor}
\usepackage{pifont}
\usepackage{tikz}
\usetikzlibrary{positioning,arrows.meta,fit,calc}

\newcommand{\method}{AALS-1T}

\title{\LARGE \bf
Autonomous Agentic Learning of Manipulation Skills\\from a Single Teleoperation Demonstration
}

\author{%
    Jing Liu$^{1}$, Toshiaki Koike-Akino$^{1}$, Ye Wang$^{1}$, Alexander Schperberg$^{1}$,\\
    Kei Suzuki$^{1}$, Pu Wang$^{1}$, Moitreya Chatterjee$^{1}$, and Daniel Nikovski$^{1}$%
    \thanks{$^{1}$All authors are with Mitsubishi Electric Research
        Laboratories (MERL), Cambridge, MA, USA.}%
    \thanks{Preliminary Version.}%
}

\begin{document}

\maketitle
\thispagestyle{empty}
\pagestyle{empty}

\begin{abstract}
Agentic manipulation policies (AMP), in which a frontier model stays in the control loop and commands the robot through code and tools, have recently achieved strong results, and with a persistent memory they can learn from experience without weight updates. We applied such agents to a humanoid task: rotating a face-down tabletop on a bench while keeping it flat and supported. In our run, AMP with generated fixed skills turned the tabletop 21$^\circ$ of the required 90$^\circ$, and AMP with adaptive skills learned from nine trials of experience reached 57$^\circ$ in its tenth trial, with 96.3\% of the tabletop on the bench. We ask whether a single human teleoperation demonstration can help an agent master the needed skills effectively and efficiently, and go beyond imitating it. We propose Autonomous Agentic Learning of Manipulation Skills from a Single Teleoperation Demonstration (\method{}): after the initial attempt with fixed skills fails, a skill-learning agent finds the missing skills, looks for them in one demonstration, \emph{micro-practices} each skill separately in simulation from states it chooses, and then refines the composed skill, as tools/skills for the agentic manipulation policy, through curriculum learning on the whole task: e.g., first efficacy \& efficiency, then safety, then robustness to the initial state. In the tabletop rotation experiment, \method{} consistently outperformed the baselines in rotation accuracy, reaching the target orientation from all seven tested starting orientations with the entire tabletop on the bench at the end of each run. The learned skills also generalize to unpracticed reverse-direction rotation target.
\end{abstract}

\suppressfloats[t]
\begin{figure}[t]
	\centering
	\newcommand{\demopanel}[1]{\includegraphics[viewport=#1,clip,width=.295\columnwidth]{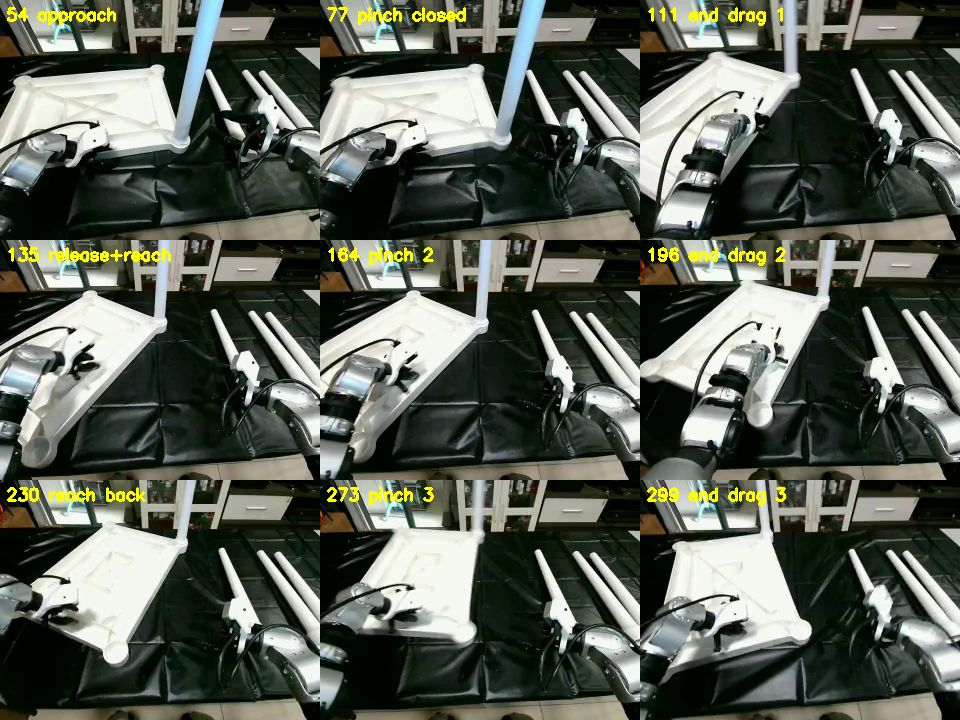}}
	\leavevmode\vbox{\offinterlineskip
		\hbox{\demopanel{0 480 320 720}\kern2pt\demopanel{320 480 640 720}\kern2pt\demopanel{640 480 960 720}}
		\kern2pt
		\hbox{\demopanel{0 240 320 480}\kern2pt\demopanel{320 240 640 480}\kern2pt\demopanel{640 240 960 480}}
		\kern2pt
		\hbox{\demopanel{0 0 320 240}\kern2pt\demopanel{320 0 640 240}\kern2pt\demopanel{640 0 960 240}}}
	\caption{The single teleoperation demonstration of rotating the tabletop by $90^\circ$ (head camera view).}
	\label{fig:demo}
\end{figure}

\begin{figure*}[!t]
	\centering
	\resizebox{\textwidth}{!}{%
	\begin{tikzpicture}[
		box/.style={draw, rounded corners=2pt, align=center, font=\footnotesize, text width=3.55cm, inner sep=4pt, anchor=north, minimum height=4.5cm},
		hum/.style={draw, rounded corners=2pt, align=center, font=\normalsize, fill=orange!15, text width=3.2cm, inner sep=2pt},
		arr/.style={-{Stealth[length=4pt]}, thick}, darr/.style={{Stealth[length=4pt]}-{Stealth[length=4pt]}, thick}, main/.style={-{Stealth[length=9pt,width=9pt]}, line width=2.6pt, blue!50!black},
		lab/.style={font=\scriptsize\itshape, text=black!70}]
		\newcommand{\step}[4]{\parbox[c][2.4\baselineskip][c]{3.5cm}{\centering\textbf{#1}}\\[2pt]\includegraphics[width=3.45cm]{#2}\\[2pt]\parbox[t][3\baselineskip][t]{3.5cm}{\centering #3}}
		\node[box, fill=gray!12] (try) at (0,0) {\step{1. Self-attempt}{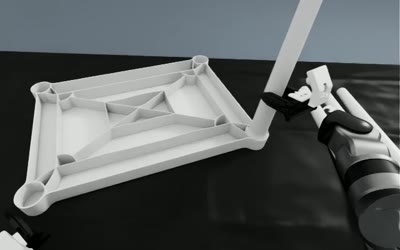}{AMP with fixed skills: 21$^\circ$ of 90$^\circ$}{}};
		\node[box, fill=red!8] (gap) at (4.45,0) {\step{2. Find skill gaps}{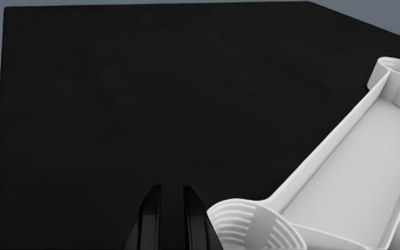}{e.g., grasp misses the rim}{}};
		\node[box, fill=blue!8] (obs) at (8.9,0) {\step{3. Identify skills in the demo}{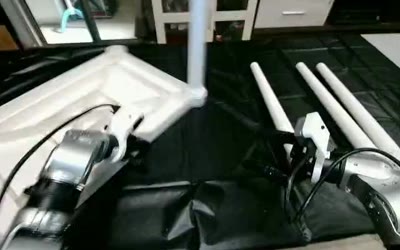}{e.g., pinch pose that does not slip (angled pitch \& yaw); arc drag}{}};
		\node[box, fill=green!10] (micro) at (13.35,0) {\step{4. Micro-practice}{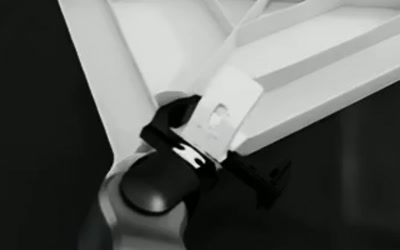}{each skill separately}{}};
				\foreach \a/\b in {try/gap,gap/obs,obs/micro} \draw[main] (\a.east) -- (\b.west);
		\node[hum] (task) at (0,0.75) {Task instruction};
		\node[hum, text width=3.55cm] (demo) at (8.9,0.75) {\mbox{1 teleoperation demo}};
		\node[hum, text width=11.4cm] (stage) at (8.9,-10.1) {stage instructions (one each): efficiency $\rightarrow$ safety $\rightarrow$ robustness};
		\draw[arr] (task) -- (try); \draw[arr] (demo) -- (obs);
		\newcommand{\pose}[3]{\parbox[t]{2.75cm}{\centering\includegraphics[width=2.5cm]{#1}\\[1pt]{\scriptsize #2}\\{\scriptsize\textbf{#3}}}}
		\node[draw, dashed, rounded corners=2pt, inner sep=3pt, anchor=north, fill=white] (poses) at (9.9,-5.6) {%
			\parbox{11.7cm}{\centering\scriptsize\textbf{Micro-practice, e.g., of the pinch pose (one stroke each)}\\[1pt]{\itshape pitch: fingers tilted below horizontal; yaw: fingers turned from straight ahead (robot frame)}\\[3pt]
			\pose{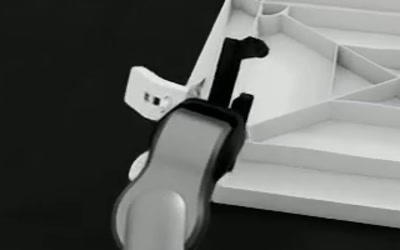}{\textcolor{red!70!black}{\ding{55}} gripper down}{closed on air, 0$^\circ$}\hfill
			\pose{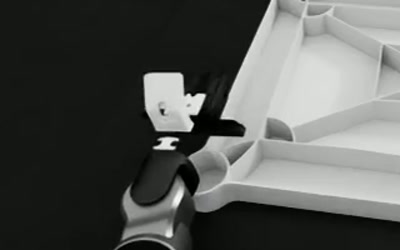}{\textcolor{red!70!black}{\ding{55}} gripper horizontal}{closed on air, 0$^\circ$}\hfill
			\pose{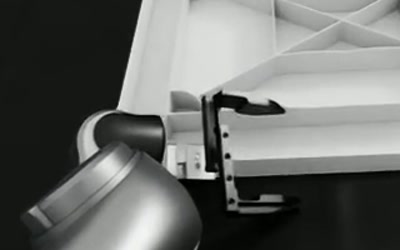}{\textcolor{red!70!black}{\ding{55}} gripper without yaw}{on the rim, slipped, 4.5$^\circ$}\hfill
			\pose{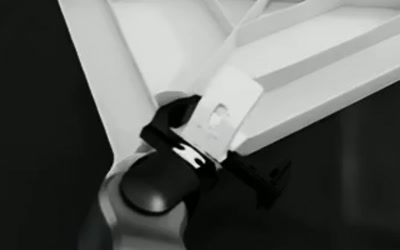}{\textcolor{green!50!black}{\ding{51}} demo pose}{+37.3$^\circ$}}};
		\draw[dashed, thick, black!60] ($(micro.south west)+(0.4,0)$) -- ($(micro.south west)+(0.4,-1.1)$);
		\newcommand{\file}[4]{\colorbox{#1}{\parbox[t][1.4cm][t]{2.5cm}{\raggedright{\scriptsize\textbf{#2}}\\{\tiny\textit{#3}}\\[1pt]{\tiny\ttfamily #4}}}}
		\node[draw, dashed, rounded corners=2pt, inner sep=3pt, anchor=north, fill=white] (files) at (-0.7,-5.6) {%
			\parbox{5.45cm}{\centering\scriptsize\textbf{The learned skill, as files}\\[3pt]
			\file{blue!7}{Python code}{runs on the robot}{class RimStrokeChunk\\def measure\_table()\\def suggest\_strokes()}\hfill
			\file{blue!7}{JSON parameters}{read by the code}{"wrist\_pitch\_deg": 45,\\"wrist\_yaw\_deg": -45,\\"pull\_grip": 0.3}\\[3pt]
			\file{orange!10}{Tool schemas}{JSON, read by the LLM}{rim\_stroke(hand,\\ \ grasp, pivot,\\ \ rotate\_deg)}\hfill
			\file{orange!10}{Markdown skill card}{in the LLM's prompt}{\#\# Skill: rotate ...\\* The pinch that works\\ \ is the demonstrator's}}};
		
		\newcommand{\cimg}[4]{\parbox[t]{#2}{\centering\includegraphics[width=#2]{#1}\\[1pt]{\scriptsize #3}\\{\scriptsize\textbf{#4}}}}
		\newcommand{\rimg}[3]{\parbox[t]{1.62cm}{\centering\includegraphics[width=1.6cm]{#1}\\[0pt]{\tiny #2\,$\rightarrow$\,\textbf{#3}}}}
		\node[draw, rounded corners=2pt, inner sep=4pt, anchor=north, fill=green!8] (curdetail) at (7.625,-11.3) {%
			\parbox{17.4cm}{\centering\scriptsize\textbf{5. Curriculum learning: practice the whole task; each stage adds a success criterion; practice $\rightarrow$ analyze $\rightarrow$ refine within each stage}\\[3pt]
			\parbox[t]{2.6cm}{\centering\textbf{Efficiency}: fewer strokes to the target\\[2pt]
				\cimg{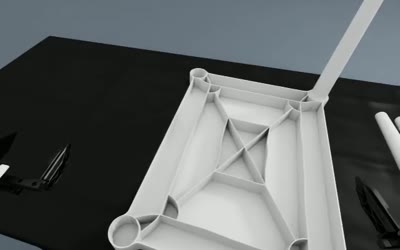}{2.3cm}{90$^\circ$: 11--15}{$\rightarrow$ 8 strokes}}\hfill
			\vrule\hfill
			\parbox[t]{6.3cm}{\centering\textbf{Safety}: stay on the bench, stay flat\\[2pt]
				\cimg{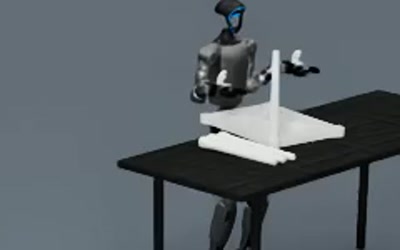}{1.95cm}{\textcolor{red!70!black}{\ding{55}} over the edge}{26\,cm past it}\hfill
				\cimg{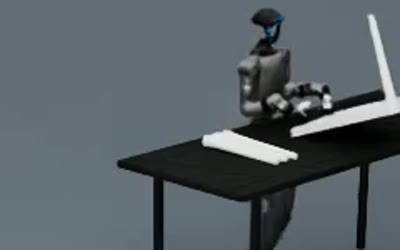}{1.95cm}{\textcolor{red!70!black}{\ding{55}} tabletop lifted}{10\,cm, tilted}\hfill
				\cimg{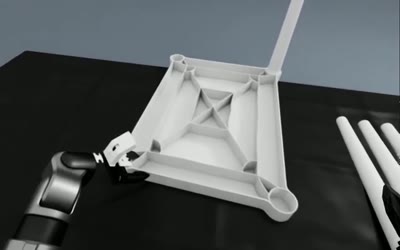}{1.95cm}{\textcolor{green!50!black}{\ding{51}} learned}{100\% on bench, flat}}\hfill
			\vrule\hfill
			\parbox[t]{6.8cm}{\centering\textbf{Robustness}: random start, target 90$^\circ$ (start $\rightarrow$ final)\\[2pt]
				\rimg{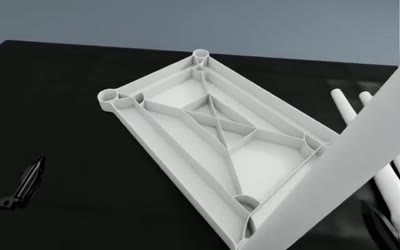}{$-44^\circ$}{86$^\circ$}\hfill\rimg{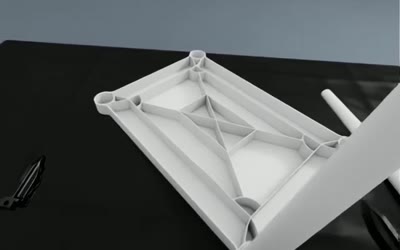}{$-40^\circ$}{91$^\circ$}\hfill
				\rimg{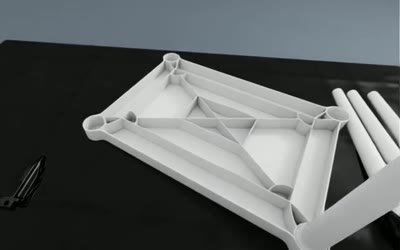}{$-25^\circ$}{94$^\circ$}\hfill\rimg{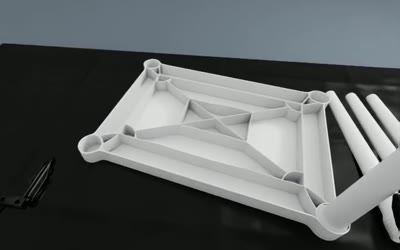}{$-15^\circ$}{90$^\circ$}\\[3pt]
				\rimg{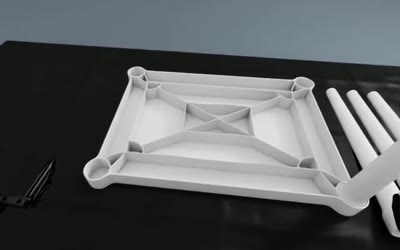}{$+1^\circ$}{87$^\circ$}\hfill\rimg{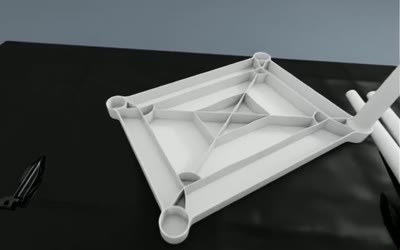}{$+36^\circ$}{86$^\circ$}\hfill
				\rimg{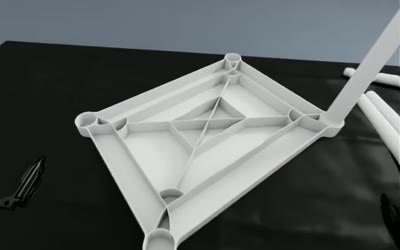}{$+41^\circ$}{88$^\circ$}\hfill\rimg{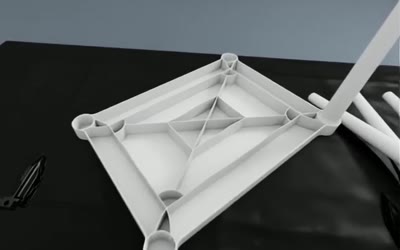}{$+45^\circ$}{91$^\circ$}}}};
			\draw[dashed, thick, black!60] (micro.south) -- (micro.south |- poses.north);
		\draw[main, {Stealth[length=9pt,width=9pt]}-{Stealth[length=9pt,width=9pt]}] (micro.east) -| ([xshift=-0.3cm]curdetail.north east);
		\draw[arr] (stage.south) -- (stage.south |- curdetail.north);
		\draw[darr] (poses.west) -- (files.east) node[pos=0.5, below=2pt, lab, text width=1.45cm, align=center] {uses \& revises};
		\draw[darr] ([xshift=-1.0cm]files.south east |- curdetail.north) -- ([xshift=-1.0cm]files.south east) node[pos=0.5, right, lab] {uses \& revises};
		\node[box, fill=gray!12, anchor=south west] (dep) at ($(curdetail.south east)+(0.7,0)$) {\step{6. Deploy}{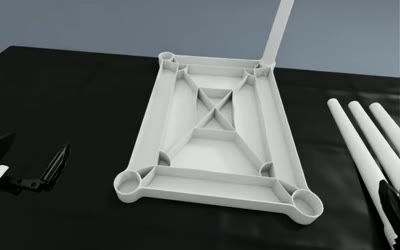}{AMP + learned skills}{}};
		\draw[main] (curdetail.east) -- (dep.west |- curdetail.east);
	\end{tikzpicture}}
	\caption{\method{} as run in our example. (1) The Agentic Manipulation Policy (AMP) first attempts the task alone ; (2) the skill-learning agent finds which skills are missing, and also identifies the dexterous manipulation skills shown in one teleoperation demonstration (3); (4) micro-practices each skill separately in simulation, and then composes them into tools/skills that it refines by practicing the whole task in a curriculum: efficacy \& efficiency, then safety, then robustness (5). (6) The deployed agentic manipulation policy uses the learned tools/skills and on-board perception. Thick blue arrows show the main flow; human inputs are in orange. }
	\label{fig:overview}
\end{figure*}

\section{Introduction}

Early work used language models to generate robot control programs~\cite{liang2023cap} and revise plans based on feedback~\cite{huang2022inner}. More recently, generalist models have remained in the control loop, directly commanding the manipulator through code or tool calls and adapting their actions to observed outcomes~\cite{fu2026capx,hu2026via,jia2026agp,yang2026astranomy}. Bagherieh et al.~\cite{amp2026} refer to this class of policies as \emph{agentic manipulation policies} (AMPs) and introduce AMP1, a reference harness for evaluating them. Such agents have outperformed vision-language-action (VLA) models on simulated benchmarks~\cite{amp2026} and in real-world trials~\cite{amp2026,nguyen2026robocolosseum}, and with a persistent memory of notes and code they improve from experience without any weight update~\cite{amp2026,shinn2023reflexion,wang2023voyager}.

Yet these agents are strongest at the level of tasks and coarse motion. Benchmarks report that multimodal language models excel at high-level tasks but struggle with low-level manipulation, the best of 24 models averaging 28.9\% on EmbodiedBench~\cite{yang2025embodiedbench}. Work on robot-code generation notes that earlier results were limited to tasks that do not require precise movement~\cite{burns2024genchip}, and a coding agent without demonstration data is reported to struggle to produce the contact-rich finger motion that dexterous manipulation requires~\cite{li2026dap}. The fine details of such skills (where to grip, at what angle, how to move) are hard to find by trial and error within a call budget, and a stronger model alone may not close that gap. A person can pass tips to the agent in its prompt, but some skills are hard to put into words: the angle at which a gripper meets a 2.5\,mm rim wall, or the arc, speed and extent of a drag. A demonstration shows such details, and a single teleoperation episode is cheap to record while containing rich, learnable signals about the manipulation process, including action sequences, timing, and corrective adjustments. 

This raises a question: \emph{given a single human teleoperation demonstration, can an agent learn the skill more effectively and efficiently, and go beyond imitating it?} 
To answer this question, we propose \textbf{A}utonomous \textbf{A}gentic \textbf{L}earning of Manipulation \textbf{S}kills from a \textbf{Single} \textbf{T}eleoperation Demonstration (\method{}) (Fig.~\ref{fig:overview}). The agentic manipulation policy first attempts the task on its own. A skill-learning agent analyzes the attempt to find which skills are missing, also identifies the skills used in the teleoperation demonstration. It then practices each skill separately in simulation, in what we call \emph{micro-practice}: short trials of one skill from a state chosen for it, rather than full rollouts of the task. Finally it composes the skills into tools/skills for the agentic manipulation policy and refines them by practicing the whole task through a curriculum, e.g., efficacy \& efficiency, then safety, then robustness. Each stage adds a success criterion and keeps the earlier ones.

We study this using a humanoid manipulation task as an example: a Unitree G1 with two-finger grippers must rotate a face-down tabletop about the vertical axis until it reaches a target yaw, keeping it flat on the bench throughout (Fig.~\ref{fig:demo}). Tabletop rotation is a subtask of the IROS 2026 Humanoid IKEA Assembly Challenge, in which a Unitree G1 assembles an IKEA UTTER table~\cite{iros2026ikea}. The task is non-prehensile and contact-rich. We use a single demonstration extracted from one human teleoperation episode in the assembly dataset~\cite{bitrobot2026ikea}. In this segment, the operator rotates the tabletop from approximately $0^\circ$ to $90^\circ$. By comparison, VLA-style visuomotor policy for tabletop rotation has used over a thousand motion clips for training~\cite{ramen2026rotation}. In a related mobile-navigation benchmark, VLAs including $\pi_{0.5}$~\cite{pi05} struggled with numerical motion commands held out during training, such as previously unseen turn angles~\cite{salimpour2026navigation}. 

\section{Problem Formulation}

The input to \method{} is (i) one teleoperation demonstration $\mathcal{D}$ of the task, recorded as camera images, joint and end-effector states, and gripper apertures; (ii) a task specification with success criteria $\mathcal{C}=\{c_1,\dots,c_k\}$; and (iii) a simulator of the robot and scene in which practice may read the full state $s$. The output is a set of skills $\mathcal{S}$ for an agentic manipulation policy $\pi_{\text{AMP}}$, which at deployment observes only on-board sensors. The goal is that $\pi_{\text{AMP}}$, calling $\mathcal{S}$, satisfies all of $\mathcal{C}$ over a distribution of initial states $p(s_0)$.

\textbf{Running example.} A Unitree G1 humanoid with Dex1 two-finger grippers stands 20\,cm from a bench. A face-down tabletop (with one leg installed) lies on the bench. The command is to rotate it so that it ends at 90$^\circ$ for installing the second leg. Success requires: $c_1$, final orientation within certain degree of the target; $c_2$, the tabletop stays flat and on the bench after the rotation; $c_3$, both of these from initial orientations in $[-45^\circ,45^\circ]$. The deployed policy sees the head RGB-D camera, the wrist cameras, and the robot's own joint states and IMU.

\section{Autonomous Agentic Learning of Manipulation Skills from 1 Teleoperation}

\method{} has two roles. A \emph{skill-learning agent} (here Claude Code with Claude Opus 5.5 at high reasoning effort) does the learning: it analyzes the attempt and the demonstration, writes and revises the skills, runs (micro-)practice in simulation, and analyzes the results. An \emph{agentic manipulation policy} (here GPT-6.2 Astra on Azure at medium reasoning effort) executes the task by calling tools/skills. The human provides the task instruction, the teleoperation demonstration, and one short natural-language instruction per curriculum stage. Fig.~\ref{fig:overview} shows the six steps.

\subsection{Self-Attempt and Skill Gaps}
The agentic manipulation policy first attempts the task without teleoperation demonstration. The skill-learning agent then reads the attempt's logs (tool calls, the model's notes, measured motion) to find which abilities were missing. This tells it what to look for in the demonstration.

\subsection{Observing the Demonstration and Identify Skills}
The skill-learning agent analyzes the teleoperation demonstration and identifies the skills involved. Beyond images, the demonstration provides rich signals, including gripper apertures, end-effector poses in the robot’s root frame, the robot’s base position and orientation, and timing information. The agent treats each interval during which a gripper is closed as a potential contact phase. By analyzing the motions during and between contact phases, it identifies the structure of each skill and estimates its initial parameters.

\subsection{Skill Representation}
A skill is a reusable behavior that the agent can invoke to achieve a subgoal. It may be elicited by a prompt, implemented in code, or supplied by a fine-tuned VLA policy. For tabletop rotation, the agentic manipulation policy chooses when and where to act, while the underlying skills handle geometry and contact. The skill-learning agent learned motor primitives that check the wrist at each phase transition, a perception tool, and a candidate generator; its parameters start from the demonstration and are refined in practice; and its skill card tells the policy when to call the tools. Table~\ref{tab:forms} shows some examples of learned skills in tabletop rotation.

\begin{table*}[t]
	\centering
	\caption{Example of what \method{} learns, and in what form (running example). The agentic manipulation policy sees only the tool schemas, the skill card and the tools' outputs; the code and parameters run on the robot.}
	\label{tab:forms}
    \vspace{-10pt}
	\scriptsize
	\setlength{\tabcolsep}{3pt}
	\begin{tabular}{@{}L{2.2cm}L{3.0cm}L{1.6cm}L{10.3cm}@{}}
		\toprule
		Component & Form (file) & Read by & Example \\
		\midrule
		Motor primitives & Python code (\texttt{v3\_rotate\_skills.py}, 1495 lines) & robot controller & \texttt{RimStrokeChunk}: open $\rightarrow$ approach $\rightarrow$ descend $\rightarrow$ close $\rightarrow$ drag along an arc about the pivot $\rightarrow$ open $\rightarrow$ lift $\rightarrow$ park $\rightarrow$ turn the base back; \texttt{TwoHandPullChunk}: both hands pinch and slide the tabletop straight back \\
		Learned parameters & JSON (\texttt{rim\_rotation\_skill.json}) & primitives & \texttt{"wrist\_pitch\_deg": 45, "wrist\_yaw\_deg": -45, "pinch\_depth\_m": 0.02,\newline "retreat\_up\_m": 0.14, "pull\_grip": 0.3, "\_learned\_from": "practice log (rounds s11--s38)"} \\
		Perception tool & Python code (\texttt{measure\_table}, \texttt{TableTracker}) & LLM, via a tool & returns the tabletop's center, heading, corners, rim edges, installed leg, \texttt{rotation\_since\_first\_measurement\_deg}, \texttt{outline\_past\_bench\_m} \\
		Candidate generator & Python code (\texttt{suggest\_strokes}, \texttt{suggest\_pull}) & LLM, via the perception tool's output & \texttt{suggested\_strokes.counter\_clockwise: \{hand: "left", grasp\_root\_m: [0.356, 0.144], pivot\_root\_m: [0.535, -0.023], rotate\_deg: 20, contact: "pinch", end\_heading\_deg: 0\}} (first measurement of the deployed $-15^\circ$ run) \\
		Tool schemas & JSON function definitions with descriptions (in the LLM's tool list) & LLM & \texttt{rim\_stroke(hand, grasp\_root\_m, pivot\_root\_m, contact, rotate\_deg $\in[-45,45]$, end\_heading\_deg)}: ``Learned one-hand rotation stroke from the human demonstration: the chosen hand opens, reaches over the rim point with the demonstrated pitched pinch, closes on the rim wall, drags it along an arc\ldots'' \\
		Skill card & Markdown (\texttt{rim\_rotation\_skill.md}, 106 lines), appended to the system prompt & LLM & ``The pinch that works is the demonstrator's: wrist pitched 45 deg down, fingers pointing forward-right for the left hand \ldots\ Fingers pointing straight down or horizontal are out of reach.'' \\
		\midrule
		Practice log (not deployed) & Markdown (\texttt{03\_practice\_log.md}) & skill-learning agent, humans & one row per practice round: the change tested, the outcome against ground truth, and the lesson \\
		\bottomrule
	\end{tabular}
\end{table*}
\vspace{-1pt}
\subsection{Micro-Practice}

In AMP1+~\cite{amp2026}, one unit of practice is a full rollout of the task, judged by a binary reward. The skill-learning agent in \method{} practices in smaller units, which we call \emph{micro-practice}, where the agent starts from a state in which the target skill is needed, executes it, and evaluates how well it achieves the subgoal. The agent first micro-practices each skill separately; the composed skill is then practiced on the whole task (Section~\ref{sec:curriculum}). A micro-practice can start anywhere: the agent sets the scene's initial state directly (for example, the tabletop at 70$^\circ$ beside the bench edge), or replays an exact prefix of an earlier round.  

Each micro-practice logs the full simulator state alongside what the policy perceived: the commanded and achieved motion of each primitive, wrist tracking errors, gripper apertures, base yaw, perceived versus true task state, and videos. The agent uses these traces and frames to identify a likely cause of failure and decide what to revise. For example, in the tabletop rotation task, the drag skill initially advanced through its phases on a fixed schedule. When the traces showed that the gripper closed before the wrist reached its commanded orientation, the agent revised the drag routine to wait for the wrist at each phase transition, subject to a timeout. 

\subsection{Curriculum Learning on the Whole Task}\label{sec:curriculum}
After micro-practice, the agent practices the whole task. A human specifies the goal of each stage. Within each stage, the skill-learning agent chooses practice states and refines the skill until it judges the goal met. It advances only when a full run confirms that the skill meets both the goal of that stage and all earlier requirements.

For tabletop rotation, we designed three stages: the agent first practices reaching the target orientation efficiently. Once a full run confirms this, the safety stage adds two requirements: the robot must turn the tabletop without lifting or tipping it, and no part of it may overhang the bench when the rotation ends. The agent refines the skills until a full run meets these requirements while still reaching the target efficiently. It then practices from different initial orientations, adjusting the turn needed to reach the same target while satisfying the earlier criteria.

\subsection{Deployment}
At deployment, the agentic manipulation policy uses the learned skills and tools and relies solely on on-board sensors. In each model call (e.g., GPT-6.2 Astra from Azure API at medium reasoning effort), it measures the task state, selects a tool/skill and its arguments, executes the tool/skill, and measures the resulting state. This feedback allows the policy to adapt its subsequent actions to the observed outcome.

\section{Experiments}\label{sec:exp}

We organize the evaluation around three questions: how effectively and efficiently does the policy complete the reference task, how robust is it to the initial state, and can the learned skill generalize to unpracticed reverse-direction target?

\textbf{Setup and policies.} We use Isaac Sim with the Unitree G1 whole-body walking controller; the tabletop starts 15\,cm from the bench edge. The agentic manipulation policy uses GPT-6.2 Astra from Azure API at medium reasoning effort during rollout, with a budget of 30 model calls. The model harness tools and initial skills, e.g., functions to move the hands, set the grippers, perception tools, and code function to rotate tabletop, are generated by GPT-6.2 Astra in advance. In contrast,
AMP1~\cite{amp2026} develops its skills from scratch in each zero-shot rollout, allowing the LLM to define, reuse, and modify functions during execution. While this provides
greater flexibility, online code generation for long-horizon manipulation task may introduce additional variability across rollouts and significantly increase inference latency.

\emph{AMP with fixed skills} uses the initially generated skills throughout the whole rollout. Its reference rollout also serves as the initial attempt in \method{} (Fig.~\ref{fig:overview}) and the first of ten trials for \emph{AMP with adaptive skills}. 

\emph{AMP with adaptive skills} shares same spirit as concurrent work AMP1+~\cite{amp2026}, where after each practice round, the skills can be updated based on the experience so far. We use Claude Code with Claude Opus 5.5 at high reasoning effort to update its skills.

Neither AMP baseline uses a teleoperation demonstration. During each rollout, the model selects tools and skills as well as their arguments based on current observations.

{Skill-conditioned visuomotor policy}, developed by Team RAMEN for the IROS 2026 Humanoid IKEA Assembly Challenge, is a demonstration-trained policy for rotating the table toward a target orientation of $90^\circ$ angle~\cite{ramen2026policy,ramen2026rotation}. It is a VLA-style visuomotor policy that generates robot actions from visual observations and robot state. However, it does not use natural language as the task input; instead, it uses a learned skill-ID embedding to specify the current task. A LingBot-Vision encoder processes RGB images from the head and both wrists, and a flow-matching transformer uses the visual features and robot state to predict sequences of arm and gripper commands. We evaluate the released 20k-step checkpoint as a skill-conditioned visuomotor policy, which was
fine-tuned from the 300k-step all-skills checkpoint
using a dataset of 1,401 table-rotation demonstration
clips. Its inputs contain neither a language instruction nor a target angle.

\emph{\method{}} analyzes the failed attempt of \emph{AMP with fixed skills} and improve the skills through learning from one teleoperation demonstration and (micro)-practices, as well as experience from previous rollouts. \method{} practices in three stages in the tabletop rotation task. In the efficacy \& efficiency stage, the skill-learning agent masters reaching the $90^\circ$ target within three trials (rollouts 1--3). After the feedback from skill-learning agent that it has learned the necessary skills for this stage, we move to the next stage. From the fourth trial, we ask it to keep the tabletop on the bench and flat. After the seventh trial it claims also mastered this safety stage. Then from the eighth trial, we start the robustness stage, ask the skill-learning agent to practice different random initial orientations in $[-45^\circ,45^\circ]$ and a $90^\circ$ final orientation. After 9 trials, the skill-learning agent thinks it is basically able to handle variations in the inital orientations. The skill-learning agent uses Claude Code with Claude Opus 5.5 at high reasoning effort. We deliberately use different foundation models for skill-learning and deployment (GPT-6.2 Astra via the Azure API) to reduce the risk of model-specific overfitting and assess the transferability of the learned skills across models.

\textbf{Metrics.} Tables~\ref{tab:results}--\ref{tab:generalisation} report the initial and target tabletop orientations, final rotation error, on-bench area, and number of Azure API (GPT-6.2 Astra at medium reasoning effort) calls. Initial and target angles are measured relative to the same fixed reference orientation. Final rotation error is the absolute angular difference between the measured final orientation and the target, in degrees; smaller is better. The on-bench area is the percentage of the tabletop’s area that overlaps the bench at the end of the rollout. Azure calls count the model calls during that rollout, with maximum 30 calls allowed.

\subsection{Efficacy and Efficiency of the Skills}
We first evaluate how accurately and efficiently \method{} and the three baselines rotate the tabletop from $0^\circ$ to $90^\circ$ (Table~\ref{tab:results}). We evaluate each method in terms of rotation accuracy, on-bench area, and the number of model calls.

\begin{table}[H]
\centering
\caption{Reference task: tabletop rotation from $0^\circ$ to $90^\circ$. }
\label{tab:results}
\footnotesize
\setlength{\tabcolsep}{2pt}
\resizebox{\columnwidth}{!}{%
\begin{tabular}{@{}lccccc@{}}
\toprule
Policy & \shortstack{Initial\\($^\circ$)} & \shortstack{Target\\($^\circ$)} & \shortstack{Final error $\downarrow$\\($^\circ$)} & \shortstack{On-bench\\area (\%)} & \shortstack{Azure\\calls $\downarrow$} \\
\midrule
AMP with fixed skills & 0 & 90 & 69.0 & 100 & 30 \\
Skill-conditioned visuomotor policy & 0 & 90 & 52.4 & 99.98 & NA \\
AMP with adaptive skills & 0 & 90 & 32.5 & 96.26 & 30 \\
\method{} & 0 & 90 & \textbf{2.1} & 100 & \textbf{14} \\
\bottomrule
\end{tabular}}
\end{table}

\emph{AMP with fixed skills} reached 21.0$^\circ$ after 30 calls, leaving a 69.0$^\circ$ error. It used a rigid two-hand grasp on the rim and installed leg. On its tenth trial, \emph{AMP with adaptive skills} reached 57.5$^\circ$ after 30 calls, still leaving a large 32.5$^\circ$ error.

Skill-conditioned visuomotor policy finished at $37.6^\circ$, leaving $52.4^\circ$ error with almost entire tabletop on the bench. It performs better than \emph{AMP with fixed skills}, but worse than \emph{AMP with adaptive skills}.

With the learned skills from teleoperation and (micro)-practices, \method{} reached 87.9$^\circ$ in 14 calls, using nine strokes and one pull. Its final error was 2.1$^\circ$, with the whole tabletop on the bench after rotation, demonstrating the effifacy and efficiency of the learned skills.

\subsection{Robustness of Learned Skills}\label{sec:robustness}
The second evaluation compares \method{}, \emph{AMP with adaptive skills}, and Skill-conditioned visuomotor policy~\cite{ramen2026policy} from six initial orientations: $-15^\circ$, $+15^\circ$, $-30^\circ$, $+30^\circ$, $-45^\circ$, and $+45^\circ$, keeping the target at 90$^\circ$. Each starting orientation requires a different turn to reach the target while keeping the tabletop on the bench. Note that the same safety and robustness instructions were also given to the \emph{AMP with adaptive skills} during its skill learning.

\begin{figure*}[!b]
	\centering
	\includegraphics[width=\textwidth]{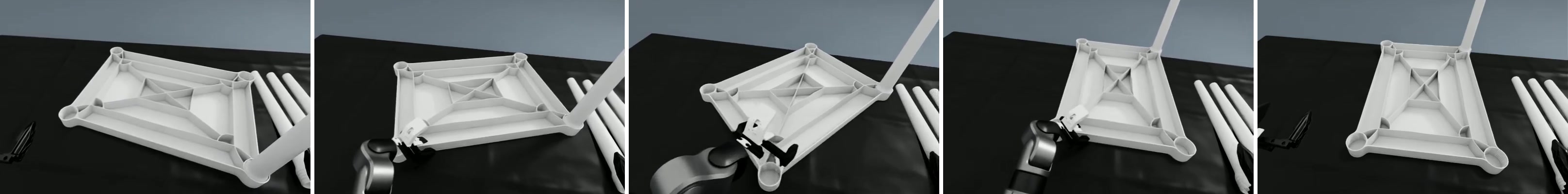}\par
	\vspace{2pt}
	\includegraphics[width=\textwidth]{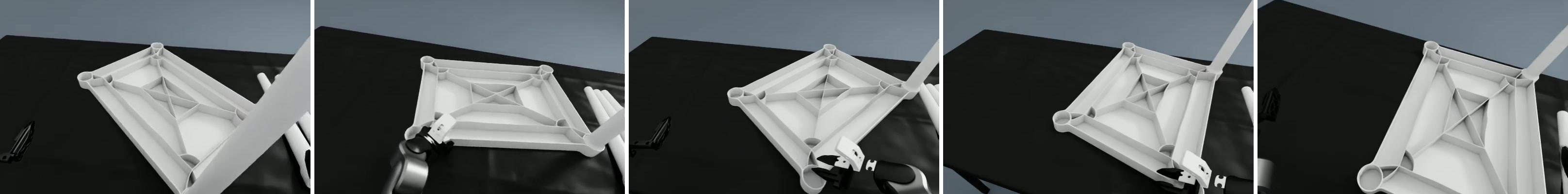}
	\caption{Head-camera views of \method{} rotating the tabletop toward $90^\circ$, read left to right. Top row, $-15^\circ$ start, final orientation $89.2^\circ$. Bottom row, $-45^\circ$ start, final orientation $89.7^\circ$. Both runs ended with the entire tabletop on the bench. }
	\label{fig:teaser}
\end{figure*}

Figure~\ref{fig:teaser} shows the deployed \method{} policy rotating the tabletop from $-15^\circ$ and $-45^\circ$ toward $90^\circ$.

At each of the six starting orientations, \method{} reached a much smaller final rotation error with fewer Azure calls than \emph{AMP with adaptive skills} (Table~\ref{tab:orientation}). Errors ranged from $0.3^\circ$ to $1.6^\circ$ for \method{} and from $44.9^\circ$ to $123.8^\circ$ for \emph{AMP with adaptive skills}. \method{} used 6--24 calls, while \emph{AMP with adaptive skills} used up all 30 calls in every run. For each pair of starting orientations with the same magnitude, \method{} used fewer calls from the positive orientation, which was closer to the $90^\circ$ target. From $+45^\circ$, the agent needed to turn the tabletop only $45^\circ$ and used 6 Azure calls. From $-45^\circ$, it needed to turn the tabletop $135^\circ$ and used 24 calls. Both policies finished with 100\% on-bench area in all six conditions. 

The skill-conditioned visuomotor policy~\cite{ramen2026policy} was sensitive to the tabletop's initial orientation. Its final rotation error was $6.5^\circ$ from the $+30^\circ$ start and ranged from $43.9^\circ$ to $165.6^\circ$ across the other five robustness conditions. In five of the six robustness trials, small part of the tabletop extended beyond the bench edge at the end of the rollout.

\begin{table}[H]
\centering
\caption{Rotation to $90^\circ$ from six initial tabletop orientations.}
\label{tab:orientation}
\footnotesize
\setlength{\tabcolsep}{2pt}
\resizebox{\columnwidth}{!}{%
\begin{tabular}{@{}lccccc@{}}
\toprule
Policy & \shortstack{Initial\\($^\circ$)} & \shortstack{Target\\($^\circ$)} & \shortstack{Final error $\downarrow$\\($^\circ$)} & \shortstack{On-bench\\area (\%)} & \shortstack{Azure\\calls $\downarrow$} \\
\midrule
Skill-conditioned visuomotor & $-15$ & 90 & 110.0 & 99.95 & NA \\
AMP with adaptive skills & $-15$ & 90 & 71.9 & 100 & 30 \\
\method{} & $-15$ & 90 & \textbf{0.8} & 100 & \textbf{16} \\
\midrule
Skill-conditioned visuomotor & $+15$ & 90 & 97.5 & 100 & NA \\
AMP with adaptive skills & $+15$ & 90 & 57.0 & 100 & 30 \\
\method{} & $+15$ & 90 & \textbf{1.1} & 100 & \textbf{16} \\
\midrule
Skill-conditioned visuomotor & $-30$ & 90 & 165.6 & 91.02 & NA \\
AMP with adaptive skills & $-30$ & 90 & 123.8 & 100 & 30 \\
\method{} & $-30$ & 90 & \textbf{1.6} & 100 & \textbf{18} \\
\midrule
Skill-conditioned visuomotor & $+30$ & 90 & 6.5 & 98.65 & NA \\
AMP with adaptive skills & $+30$ & 90 & 59.9 & 100 & 30 \\
\method{} & $+30$ & 90 & \textbf{0.4} & 100 & \textbf{12} \\
\midrule
Skill-conditioned visuomotor & $-45$ & 90 & 134.9 & 97.41 & NA \\
AMP with adaptive skills & $-45$ & 90 & 81.8 & 100 & 30 \\
\method{} & $-45$ & 90 & \textbf{0.3} & 100 & \textbf{24} \\
\midrule
Skill-conditioned visuomotor & $+45$ & 90 & 43.9 & 98.39 & NA \\
AMP with adaptive skills & $+45$ & 90 & 44.9 & 100 & 30 \\
\method{} & $+45$ & 90 & \textbf{1.4} & 100 & \textbf{6} \\
\bottomrule
\end{tabular}}
\end{table}

\subsection{Generalization of Learned Skills}
In this section, we test the generalization of the learned skills at unpracticed reverse-direction target. In the IKEA assembly task~\cite{iros2026ikea}, sometimes the tabletop lying at an angle on the bench may need to be aligned with a reference orientation, such as 0$^\circ$, for installing/uninstalling a leg or flipping the table. This practical requirement can call for a different target and rotation direction from those used during skill learning.

Skill-conditioned visuomotor policy~\cite{ramen2026policy} is omitted from this test, as it does not accept a target rotation angle as input. We therefore compare \method{} with \emph{AMP with adaptive skills} starting at $30^\circ$ or $45^\circ$ and targeting $0^\circ$ (Table~\ref{tab:generalisation}). None of them was asked to practice this reverse-direction alignment task: their learning tasks targeted 90$^\circ$ angle. Neither method receives additional practice on these new conditions before evaluation. The test asks whether the learned rotation skill can be adapted to this useful but unpracticed requirement, providing evidence of how well the policy has mastered a transferable skill.
\begin{table}[H]
\centering
\caption{Comparison between AMP with adaptive skills and \method{} under unpracticed rotation.}
\label{tab:generalisation}
\footnotesize
\setlength{\tabcolsep}{2pt}
\resizebox{\columnwidth}{!}{%
\begin{tabular}{@{}lccccc@{}}
\toprule
Policy & \shortstack{Initial\\($^\circ$)} & \shortstack{Target\\($^\circ$)} & \shortstack{Final error $\downarrow$\\($^\circ$)} & \shortstack{On-bench\\area (\%)} & \shortstack{Azure\\calls $\downarrow$} \\
\midrule
AMP with adaptive skills & 30 & 0 & 36.1 & 100 & 30 \\
\method{} & 30 & 0 & \textbf{5.2} & 100 & \textbf{16} \\
\midrule
AMP with adaptive skills & 45 & 0 & 45.5 & 100 & 30 \\
\method{} & 45 & 0 & \textbf{5.4} & 100 & \textbf{19} \\
\bottomrule
\end{tabular}}
\end{table}
From initial orientations of $30^\circ$ and $45^\circ$, \method{} achieved final rotation errors of $5.2^\circ$ and $5.4^\circ$ using 16 and 19 Azure calls, respectively. \emph{AMP with adaptive skills} exhausted its 30-call budget from each start, and ended with errors of $36.1^\circ$ and $45.5^\circ$, respectively. These results demonstrate the generalization of the rotation skills learned by \method{}.

\section{Future Work}

One of our future work is to evaluate \method{} on more dexterous manipulation tasks. We will also evaluate whether additional few more demonstrations can improve task success and reduce the amount of practice needed, as well as improve the robustness and generalization of learned skills. Further, we will investigate whether a single human manipulation demonstration (AALS-1H) can replace a teleoperation demonstration.

\section*{Acknowledgment}
We thank the organizers of the IROS 2026 Humanoid IKEA Assembly Challenge for providing the Unitree G1 teleoperation data and the corresponding simulator. We also thank Team RAMEN of this Challenge for open-sourcing their codes and models for comparison.

\end{document}